\documentclass[10pt,twocolumn,letterpaper]{article}

\usepackage[pagenumbers]{cvpr} 

\definecolor{cvprblue}{rgb}{0.21,0.49,0.74}
\usepackage[pagebackref,breaklinks,colorlinks,allcolors=cvprblue]{hyperref}
\usepackage{graphicx}
\usepackage{amsmath}
\usepackage{amssymb}
\usepackage{booktabs}
\usepackage{multirow} 
\usepackage[table]{xcolor} 
\usepackage{mathtools}
\usepackage{multirow}
\usepackage{xcolor}
\usepackage{makecell}
\usepackage[table]{xcolor}
\definecolor{graytext}{RGB}{145,145,145}
\definecolor{rowgray}{RGB}{242,242,242}
\definecolor{bestred}{RGB}{255,218,214}
\definecolor{secondblue}{RGB}{220,220,255}

\definecolor{curveblue}{HTML}{1F77B4}
\definecolor{curveorange}{HTML}{FF7F0E}

\def\confName{CVPR}
\def\confYear{2027}

\title{ToTo: Token Topology Evolution for Unified Multimodal Personalization}

\author{
Lidong Xie$^{1}$ \quad
Fumin Cai$^{1}$ \quad
Junjun Pan$^{1}$ \quad
Fan Lyu$^{2}$\\
$^{1}$State Key Laboratory of Virtual Reality Technology and Systems,
Beihang University, Beijing, China\\
$^{2}$Computer Vision Center, Universitat Aut\`onoma de Barcelona, Spain\\
}

\begin{document}
\maketitle
\begin{abstract}
Unified multimodal models provide a promising foundation for personalized understanding (U) and generation (G) through learnable concept tokens. However, their distinct optimization objectives may cause cross-task interference. Existing methods adopt predefined token-sharing designs to alleviate such conflicts, but their effectiveness may diminish as training progresses. We reveal that U-G conflicts vary across token pairs and evolve throughout training, such that representations benefiting from sharing at one stage may require separation at another. To address this challenge, we propose ToTo, a lightweight framework that dynamically adjusts the sharing topology of personalized token atoms to accommodate evolving U-G interactions. Its core mechanism, Adaptive Token Topology Evolution, combines Negative-Transfer-Guided Splitting to identify and separate conflicting representations with Compatibility-Guided Merging to restore beneficial sharing. We further introduce Selective Topology Rollback, which verifies provisional topology transitions and selectively reverts unfavorable changes. 
Extensive experiments across diverse personalized concepts and benchmarks demonstrate that ToTo achieves a better understanding--generation balance than fixed token-sharing strategies while maintaining lightweight personalization.
\end{abstract}    

\section{Introduction}
\label{sec:intro}

\begin{figure}[t]
\centering
\includegraphics[width=1\columnwidth]{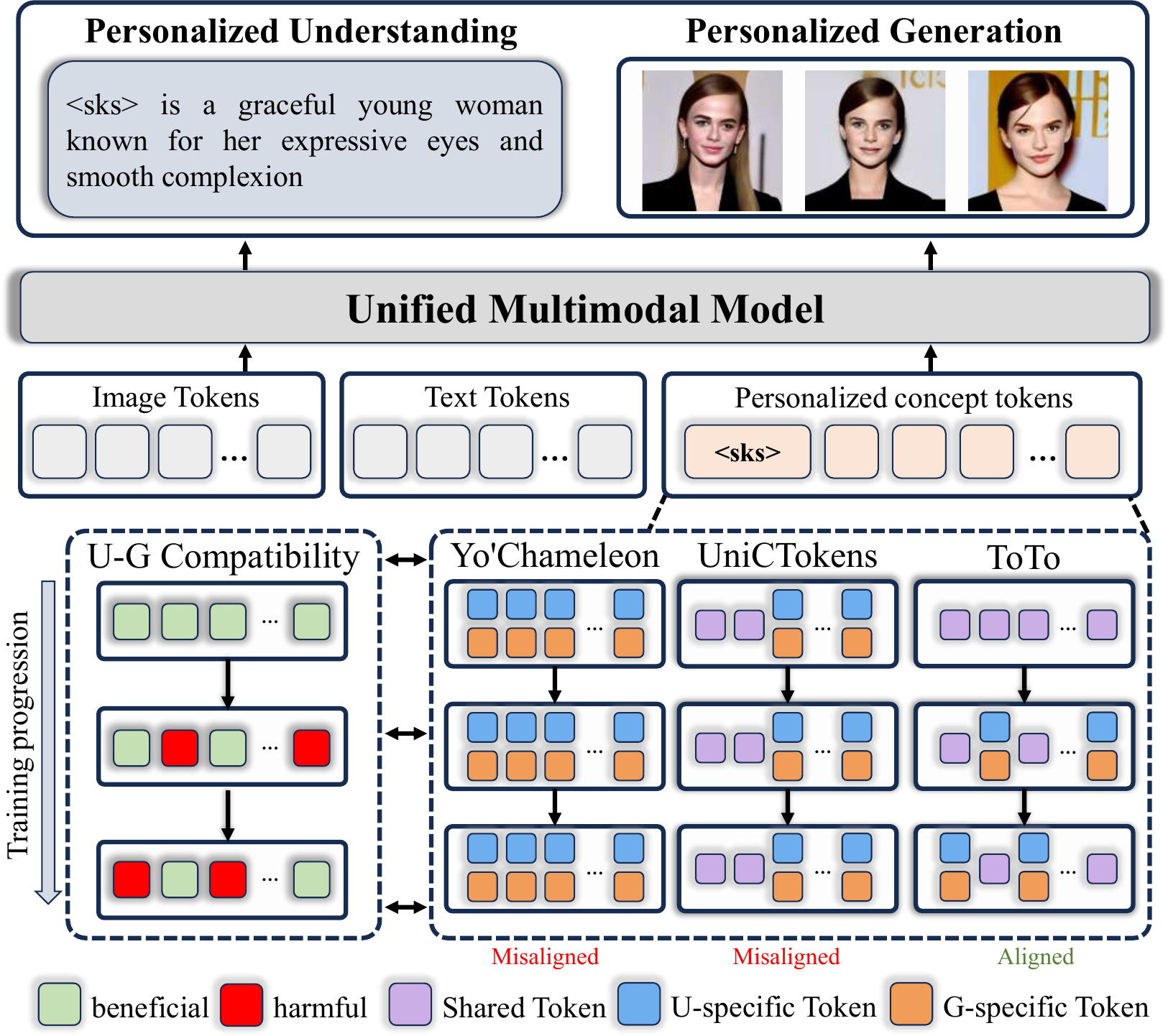}
\caption{
Comparison of token topologies for unified multimodal personalization.
U-G sharing compatibility differs across tokens and evolves during training.
While Yo'Chameleon and UniCTokens use fixed token configurations, ToTo adjusts token sharing as these interactions evolve.
}
\label{intro}
\end{figure}

\begin{figure}[t]
\centering
\includegraphics[width=\columnwidth]{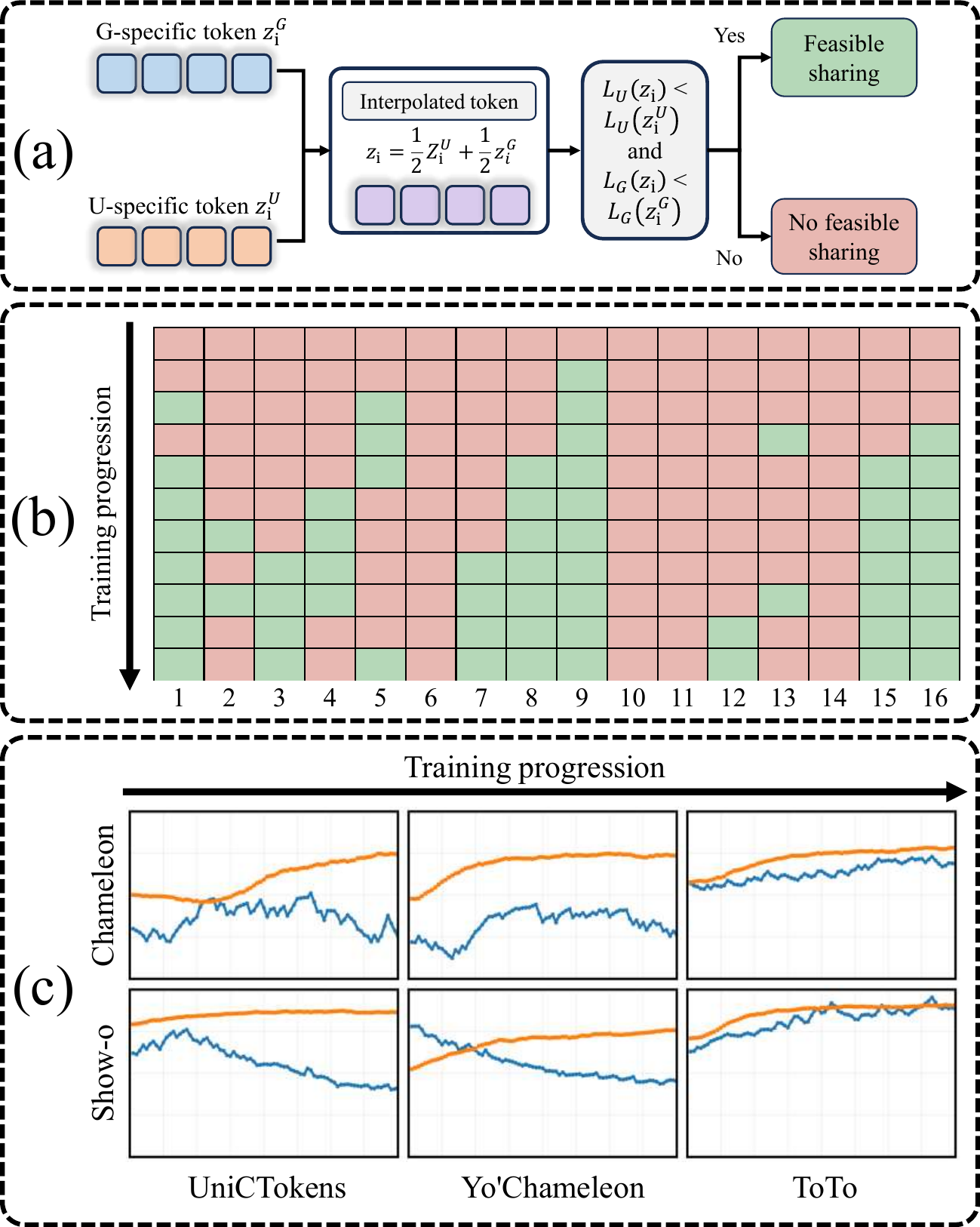}
\caption{
Analysis of dynamic U-G conflicts and token-sharing compatibility.
(a) Evaluating sharing compatibility by interpolating U-G-specific token embeddings.
(b) Token-wise sharing feasibility across training steps, where green and red indicate feasible and infeasible sharing under the tested interpolations, respectively.
(c) Rec. Weight (\textcolor{curveblue}{blue}) and CLIP-I (\textcolor{curveorange}{orange}) trajectories under fixed token designs and ToTo on Chameleon (top) and Show-o (bottom).
}
\label{motivation}
\end{figure}

Unified multimodal models~\cite{showo, Chameloen, Janus, SEED-LLaMA} have made substantial progress in combining visual understanding and image generation within a single architecture.
However, these models often lack knowledge of user-specific concepts.
Unified multimodal personalization (UMP) seeks to address this limitation by enabling both understanding (U) and generation (G) of personalized subjects.
For example, given a few images of a user's pet, the model should recognize it, answer questions about it, and generate new images of the same pet in different scenes.

Existing methods typically introduce learnable concept tokens to represent user-specific knowledge within unified models~\cite{YoChameleon, UniCTokens}.
Although U and G involve the same personalized concept, they emphasize different aspects of its representation: U relies on discriminative identity cues~\cite{MyVLM,YoLLaVA}, whereas G requires detailed appearance information to generate the subject faithfully~\cite{DreamBooth,PhotoMaker}.
Sharing tokens can facilitate knowledge transfer but may also cause cross-task interference~\cite{GradNorm,PCGrad,CAGrad,NashMTL,CrossStitch,AdaShare,Recon,ModSquad,HiPro,DynamicMTLTopology}, while separating them can reduce such interference at the cost of limiting useful sharing~\cite{Co-Reinforcement,HermesFlow,GvU,Transferability}.
As illustrated in Fig.~\ref{intro}, existing methods address this trade-off through different token topologies, defined by how concept tokens are shared or separated between U and G.
Yo'Chameleon~\cite{YoChameleon} uses separate U-G representations, whereas UniCTokens~\cite{UniCTokens} combines shared and task-specific tokens.
However, as personalized tokens are optimized during training, their sharing compatibility may change, while fixed token topologies cannot adjust when sharing causes interference or separation limits useful knowledge transfer.

Such U-G conflicts require careful balancing, since improving one task can come at the expense of the other during training.
We investigate this issue through a token interpolation experiment that tests whether sharing independently optimized U-G representations benefits both tasks.
Our results show that sharing compatibility differs across token pairs and changes over training, with some pairs benefiting from sharing and others exhibiting negative transfer.
The competing Rec. Weight and CLIP-I trajectories on Chameleon and Show-o further illustrate the difficulty of balancing U and G under fixed token topologies.
Further experimental details and analysis are provided in Sec.~\ref{sec:motivation}.
These observations suggest that the token topology should adapt to changes in U-G compatibility, reducing harmful interference while retaining opportunities for beneficial sharing.

We therefore propose ToTo, a lightweight framework for adaptive token topology evolution in unified multimodal personalization.
ToTo represents each personalized concept using token atoms whose topology can evolve as U-G compatibility changes during training.
We introduce Adaptive Token Topology Evolution (ATTE), which adjusts the token topology in both directions through Negative-Transfer-Guided Splitting and Compatibility-Guided Merging.
Splitting identifies shared atoms that cause harmful cross-task interference and separates their U-G representations, while merging detects compatible task-specific atoms and reunifies them to encourage knowledge sharing.
We further develop Selective Topology Rollback, which provisionally applies topology transitions, evaluates their effects after subsequent optimization, and reverts changes that negatively affect the U-G balance.
Together, these mechanisms allow ToTo to adjust the token topology throughout personalization, reducing U-G conflicts while retaining beneficial knowledge transfer.

Our contributions are summarized as follows:
\begin{itemize}

\item We reveal that U-G conflicts evolve during personalization and vary across tokens, highlighting the limitations of fixed token topologies.

\item We propose ToTo, which adaptively evolves token topology through Negative-Transfer-Guided Splitting and Compatibility-Guided Merging, with Selective Topology Rollback to verify topology changes.

\item Extensive experiments demonstrate that ToTo improves both personalized understanding and generation compared with existing methods.

\end{itemize}

\section{Related Work}

\noindent\textbf{Unified Multimodal Models}.
Recent multimodal models unify visual understanding and image generation within a single architecture, including OFA~\cite{OFA}, Unified-IO~\cite{UNIFIED-IO}, SEED-LLaMA~\cite{SEED-LLaMA}, LaVIT~\cite{LaVIT}, Show-o~\cite{showo}, Chameleon~\cite{Chameloen}, Janus~\cite{Janus}, VILA-U~\cite{VILA-U}, and Transfusion~\cite{Transfusion}.
These models provide a foundation for unified personalization by enabling understanding and generation within a shared framework.
However, the two tasks involve both shared knowledge and distinct optimization objectives, potentially leading to beneficial transfer or cross-task interference~\cite{Co-Reinforcement,HermesFlow,GvU,Transferability}.
Balancing these interactions remains important for unified personalization.

\noindent\textbf{Multimodal Personalization}.
Existing methods primarily focus on subject-driven generation~\cite{TextualInversion,DreamBooth,CustomDiffusion,BLIPDiffusion,PhotoMaker} or personalized visual understanding~\cite{MyVLM,YoLLaVA}.
Recent unified approaches explore different representation designs to support both tasks.
Yo'Chameleon~\cite{YoChameleon} employs separate U-G representations, UniCTokens~\cite{UniCTokens} combines shared and task-specific tokens, and OmniPersona~\cite{OmniPersona} adopts structurally decoupled representations.
However, these methods rely on predefined sharing structures that remain fixed during adaptation.
In contrast, ToTo dynamically adjusts token-sharing topology to accommodate evolving U-G compatibility while preserving beneficial knowledge transfer.

\section{Method}
\label{sec:method}

\begin{figure*}[!t]
\centering
\includegraphics[width=\textwidth]{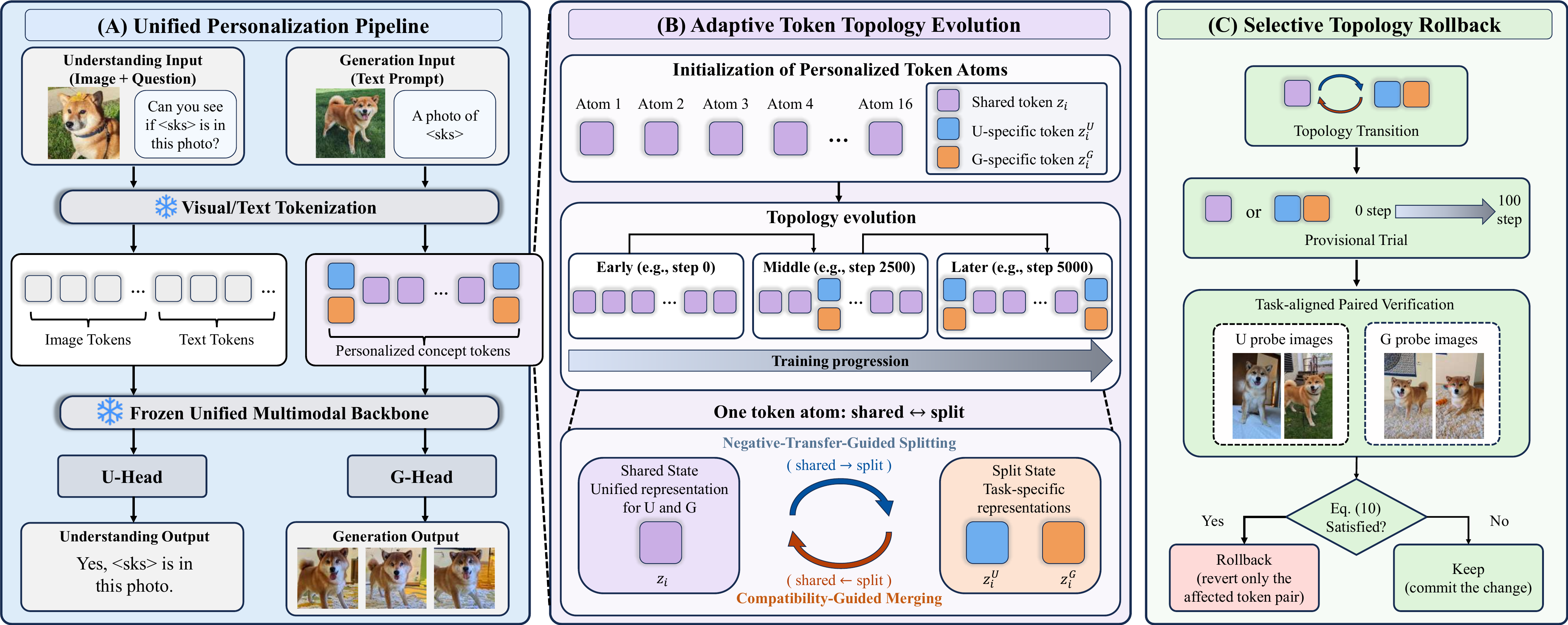}
\caption{Overview of ToTo.
(A) Personalized concept tokens support understanding and generation
within a frozen unified backbone.
(B) Adaptive Token Topology Evolution applies
Negative-Transfer-Guided Splitting and Compatibility-Guided
Merging to adapt U-G token sharing.
(C) Selective Topology Rollback verifies provisional changes and
reverts unfavorable transitions.}
\label{framework}
\end{figure*}

\subsection{U-G Conflict in UMP}

\label{sec:motivation}

Given a pretrained unified multimodal model $\mathcal{M}_{\theta}$ and a user-specific concept $c$, unified multimodal personalization (UMP) aims to enable both understanding (U) and generation (G) within the same model.
We denote their respective training objectives by $\mathcal{L}_U$ and $\mathcal{L}_G$.
Existing methods~\cite{UniCTokens,YoChameleon} typically introduce learnable concept tokens while keeping the pretrained backbone frozen.
However, their fixed token-sharing designs struggle to balance beneficial knowledge sharing and cross-task interference.

To investigate this limitation, we independently optimize U-G tokens and examine their sharing compatibility through the interpolation analysis in Fig.~\ref{motivation}(a).
Fig.~\ref{motivation}(b) reveals that compatibility varies across token pairs and training stages, with previously compatible pairs becoming conflicting and vice versa.
As shown in Fig.~\ref{motivation}(c), fixed token designs exhibit U-G performance trade-offs on both Chameleon and Show-o.
These findings suggest that token-sharing decisions should adapt to evolving U-G compatibility rather than remain fixed throughout training.

Motivated by these observations, we propose ToTo, a lightweight framework for adaptive token sharing, as illustrated in Fig.~\ref{framework}.
ToTo maintains a frozen unified backbone with separate U-G experts and represents each personalized concept using $K$ token atoms:
$\mathcal{Z}=\left\{(\mathbf{z}_i^U,\mathbf{z}_i^G)\right\}_{i=1}^{K}$.
Each atom can be shared, with tied embeddings $\mathbf{z}_i^U=\mathbf{z}_i^G=\mathbf{z}_i$, or split, with independently trainable U-G embeddings.
The collective shared/split states of these atoms define the token-sharing topology.
Starting from an all-shared initialization, ToTo adaptively evolves this topology according to changing U-G compatibility.

To achieve this evolution, we introduce Adaptive Token Topology Evolution (ATTE), which combines Negative-Transfer-Guided Splitting (NTGS) to separate conflicting shared atoms and Compatibility-Guided Merging (CGM) to reunify compatible task-specific atoms.
Since topology decisions based on local compatibility may be unreliable, Selective Topology Rollback (STR) further verifies provisional transitions through subsequent optimization and selectively reverts unfavorable changes.
Together, these mechanisms dynamically adjust the token-sharing topology without directly modifying the pretrained backbone or U-G experts during topology transitions.

\subsection{Adaptive Token Topology Evolution}
\label{sec:atte}

ATTE updates the token topology according to observed interactions
between U and G. Rather than relying only on gradient agreement, it
uses task-aligned probes to decide when shared tokens should specialize and when split tokens can safely share knowledge again.

\noindent\textbf{Negative-Transfer-Guided Splitting.}
A straightforward way to identify U-G conflict is to compare the gradients of the
two objectives. However, gradient disagreement only characterizes the geometric
relation between two optimization directions and does not necessarily imply that
optimizing one task actually degrades the other. Since our goal is to determine
whether a shared representation should remain shared, we instead directly measure
the cross-task consequence of a task-specific update.

For a shared token atom $i$, we compute the task-specific gradients
\begin{equation}
\mathbf{g}_{i}^{U}
=
\nabla_{\mathbf{z}_{i}}\mathcal{L}_{U},
\qquad
\mathbf{g}_{i}^{G}
=
\nabla_{\mathbf{z}_{i}}\mathcal{L}_{G}.
\label{eq:task_gradients}
\end{equation}
We then construct a virtual update along the normalized descent direction of one
task and evaluate its influence on the other task using the same minibatch.
For example, the transfer from U to G is measured as
\begin{equation}
T_{U\rightarrow G}^{i}
=
\frac{
\mathcal{L}_{G}(\mathbf{z}_{i})
-
\mathcal{L}_{G}
\left(
\mathbf{z}_{i}
-
\rho_i
\frac{\mathbf{g}_{i}^{U}}
{\|\mathbf{g}_{i}^{U}\|_2+\epsilon}
\right)
}{
|\mathcal{L}_{G}(\mathbf{z}_{i})|+\epsilon
},
\label{eq:u2g_transfer}
\end{equation}
and $T_{G\rightarrow U}^{i}$ is defined symmetrically.
Here, $\rho_i>0$ controls the virtual update magnitude, and only the probed token atom is perturbed.

The normalized perturbation removes the influence of task-dependent gradient
magnitude, allowing the probe to focus on whether the update direction
itself is beneficial or harmful. Meanwhile, expressing the loss variation
relatively reduces sensitivity to the different numerical scales of the U and G
objectives. Under this definition,
$T_{a\rightarrow b}^{i}>0$ indicates that optimizing task $a$ also benefits task
$b$, whereas $T_{a\rightarrow b}^{i}<0$ indicates negative transfer.

A single minibatch, however, may provide an unreliable estimate of the underlying
U-G interaction. We therefore accumulate transfer evidence across successive
probes using an exponential moving average (EMA):
\begin{equation}
\widehat{T}_{a\rightarrow b}^{i,(t)}
=
\beta
\widehat{T}_{a\rightarrow b}^{i,(t-1)}
+
(1-\beta)
T_{a\rightarrow b}^{i,(t)}.
\label{eq:transfer_ema}
\end{equation}
NTGS is triggered only when
\begin{equation}
\min
\left(
\widehat{T}_{U\rightarrow G}^{i},
\widehat{T}_{G\rightarrow U}^{i}
\right)
<
-\tau_{S}
\label{eq:Splitting_condition}
\end{equation}
persists for consecutive topology probes.
The shared pair is then separated into
$\left(\mathbf{z}_{i}^{U},\mathbf{z}_{i}^{G}\right)$, after which the two
representations are optimized independently.
In this way, ToTo introduces task-specific capacity only after observing
persistent evidence that sharing is detrimental, rather than separating U and G
prematurely.

\noindent\textbf{Compatibility-Guided Merging.}
NTGS reduces destructive interference, but a one-way split process would
eventually drive personalized representations toward complete separation and lose
the potential benefit of cross-task collaboration. We therefore periodically
reassess whether independently optimized U-G representations can safely share
knowledge again.

For a split pair, we first construct a symmetric shared candidate
$\bar{\mathbf{z}}_{i}
=
\frac{
\mathbf{z}_{i}^{U}
+
\mathbf{z}_{i}^{G}
}{2}.$
Importantly, this arithmetic center is used only as a
parameter-free compatibility probe, rather than directly serving as the
final merged representation. It provides a neutral hypothesis for testing whether
the two specialized representations have moved into a region that can jointly
support both tasks, without introducing an additional learnable merging module.

For each task $k\in\{U,G\}$, we quantify the effect of hypothetical sharing by
\begin{equation}
F_{k}^{i}
=
\frac{
\mathcal{L}_{k}(\mathbf{z}_{i}^{k})
-
\mathcal{L}_{k}(\bar{\mathbf{z}}_{i})
}{
|\mathcal{L}_{k}(\mathbf{z}_{i}^{k})|+\epsilon
}.
\label{eq:Merging_score}
\end{equation}
Thus, $F_{k}^{i}\geq0$ indicates that replacing the task-specific representation
with the shared candidate does not increase the loss of task $k$.
As in NTGS, we temporally smooth the compatibility evidence as
\begin{equation}
\widehat{F}_{k}^{i,(t)}
=
\beta
\widehat{F}_{k}^{i,(t-1)}
+
(1-\beta)
F_{k}^{i,(t)},
\qquad
k\in\{U,G\}.
\label{eq:Merging_ema}
\end{equation}
A split pair becomes eligible for CGM only when
$\min
\left(
\widehat{F}_{U}^{i},
\widehat{F}_{G}^{i}
\right)
\geq
\tau_{M}$
persists across consecutive probes.
We additionally require the pair to remain split for a minimum residence period
before CGM can be considered. This prevents premature re-merging before the two
task-specific representations have had sufficient opportunity to specialize and
reduces rapid oscillation between the two topology states.

Passing the compatibility test determines whether the representations can
be shared, but the arithmetic midpoint is not necessarily the best
representation at which they should be merged. The two tokens have been
independently optimized after NTGS and may encode complementary
task-specific information. We therefore use the midpoint only as
an initialization,
$\mathbf{c}_{i}^{(0)}
=
\bar{\mathbf{z}}_{i}$,
and perform a short joint refinement of the shared center
using the U-G objectives:
\begin{equation}
\mathcal{J}_{i}(\mathbf{c})
=
\lambda_U\mathcal{L}_{U}(\mathbf{c})
+
\lambda_G\mathcal{L}_{G}(\mathbf{c}).
\label{eq:center_objective}
\end{equation}
Here, $\mathcal{L}_{U}(\mathbf{c})$ and
$\mathcal{L}_{G}(\mathbf{c})$ evaluate the respective
task losses using $\mathbf{c}$ as the shared embedding,
with $\lambda_U$ and $\lambda_G$ denoting task weights.
Starting from $\mathbf{c}_{i}^{(0)}$, we update the candidate
center for a small number of steps:
\begin{equation}
\mathbf{c}_{i}^{(m+1)}
=
\mathbf{c}_{i}^{(m)}
-
\eta_c
\frac{
\nabla_{\mathbf{c}}\mathcal{J}_{i}
\left(\mathbf{c}_{i}^{(m)}\right)
}{
\left\|
\nabla_{\mathbf{c}}\mathcal{J}_{i}
\left(\mathbf{c}_{i}^{(m)}\right)
\right\|_2+\epsilon
}.
\label{eq:center_refinement}
\end{equation}
Only the candidate shared embedding is updated during
this refinement, while all other parameters remain fixed.
After $M$ local refinement steps, the pair is returned
to the shared state by
$\mathbf{z}_{i}^{U}
=
\mathbf{z}_{i}^{G}
=
\mathbf{c}_{i}^{(M)}$.
This separates the two roles involved in CGM: the arithmetic
center provides a lightweight test of whether to merge,
while the subsequent joint refinement determines where
to merge. No persistent merging module is introduced.

Finally, whenever a token pair enters a new shared or split episode, its accumulated
topology evidence is reset. This ensures that subsequent NTGS or CGM decisions
are based on interactions observed under the current topology rather than stale
statistics inherited from a previous state.

\subsection{Selective Topology Rollback}
\label{sec:rollback}

Although the topology decisions in ATTE are supported by temporally accumulated
evidence, they are still inferred from local counterfactual probes.
A transition that appears favorable at the moment of switching may become
unfavorable after the model has been optimized under the new topology.
Therefore, STR treats each NTGS or CGM transition as provisional
and verifies its effect after a short period of actual training.
If the new topology fails to provide a reliable benefit, STR selectively
reverts the affected token pair while preserving the remaining optimization progress.

\noindent\textbf{STR Verification.}
After a topology transition, the model continues training under the new state for
a short trial period.
We then compare the resulting current state, denoted by
$\Theta_{\mathrm{cur}}$, with an event-specific inverse state
$\Theta_{\mathrm{undo}}$ that represents the effect of undoing the transition.

A direct comparison between two independently sampled evaluations would introduce
considerable stochastic noise, especially for the generation objective.
STR therefore performs a paired evaluation in which Current and Undo use the same
sampled image identities and identical stochastic conditions.
This design makes their difference primarily reflect the topology transition rather
than randomness from data sampling, masking, or condition dropout.

For task $k\in\{U,G\}$, we define the relative rollback effect as
\begin{equation}
R_k
=
\frac{
\mathcal{L}_{k}(\Theta_{\mathrm{undo}})
-
\mathcal{L}_{k}(\Theta_{\mathrm{cur}})
}{
|\mathcal{L}_{k}(\Theta_{\mathrm{cur}})|+\epsilon
}.
\label{eq:rollback_score}
\end{equation}
Under this definition, $R_k<0$ indicates that undoing the topology transition
reduces the loss of task $k$, while $R_k>0$ favors retaining the current topology.

\noindent\textbf{STR Decision Criterion.}
One possible strategy is to compare the weighted objective
$\lambda_U\mathcal{L}_U+\lambda_G\mathcal{L}_G$ between Current and Undo.
However, such scalarization may hide a substantial degradation of one task behind
a larger improvement of the other.
This is undesirable for unified personalization, where both understanding and
generation should be preserved.

STR uses a conservative two-objective criterion and triggers rollback only
when undoing the transition meaningfully improves at least one task without
substantially degrading the other:
\begin{equation}
\max(R_U,R_G)
\leq
\tau_R,
\qquad
\min(R_U,R_G)
\leq
-\tau_R,
\label{eq:rollback_condition}
\end{equation}
where $\tau_R > 0$ controls both the tolerated degradation
and the minimum required improvement.
Otherwise, the transitioned topology is retained.
This criterion limits cross-task degradation while allowing
beneficial topology corrections.

\noindent\textbf{STR after NTGS.}
Following an NTGS transition, a previously shared pair is separated into
independently optimized U-G representations.
If the STR rollback criterion is satisfied, we restore the affected pair to its pre-transition shared representation:
$\mathbf{z}_{i}^{U}
=
\mathbf{z}_{i}^{G}
=
\mathbf{z}_{i}^{\mathrm{pre}}$.
Importantly, we only revert the personalized token pair involved in the topology
event rather than restoring the entire model state.
Thus, optimization progress unrelated to this transition is retained.

\begin{table*}[!th]
\centering
\caption{
Quantitative comparison on UnifyBench.
TP = Text Prompt.
IP = Image Prompt.
PARG = Personalized Attribute-Reasoning Generation. The \protect\colorbox{bestred}{best} and \protect\colorbox{secondblue}{second best} are highlighted.
}
\setlength{\tabcolsep}{3.2pt}
\renewcommand{\arraystretch}{1.08}
\resizebox{\textwidth}{!}{
\begin{tabular}{
    c|l|c|c|c||   
    c|cc|cc||      
    ccc|c||        
    cc             
}
\hline
\multirow{3}{*}{\textbf{Type}}
& \multirow{3}{*}{\textbf{Methods}}
& \multirow{3}{*}{\shortstack{\textbf{Model}\\\textbf{Size}}}
& \multirow{3}{*}{\textbf{Token}}
& \multirow{3}{*}{\shortstack{\textbf{Training}\\\textbf{Images}}}
& \multicolumn{5}{c||}{\textbf{Personalized Understanding}}
& \multicolumn{4}{c||}{\textbf{Personalized Generation}}
& \multicolumn{2}{c}{\multirow{2}{*}{\textbf{PARG}}}
\\
\cline{6-10} \cline{11-14}

& & & & &
\multicolumn{1}{c|}{\textbf{Rec.}} &
\multicolumn{2}{c|}{\textbf{VQA}} &
\multicolumn{2}{c||}{\textbf{QA}} &
\multicolumn{3}{c|}{\textbf{Pure Gen.}} &
\multicolumn{1}{c||}{\textbf{People Gen.}} &
\multicolumn{2}{c}{}
\\
\cline{6-6} \cline{7-8} \cline{9-10} \cline{11-13} \cline{14-14} \cline{15-16}

& & & & &
\textbf{Weight} & \textbf{BLEU} & \textbf{GPT} & \textbf{BLEU} & \textbf{GPT} &
\textbf{CLIP-I} & \textbf{CLIP-T} & \textbf{DINO} & \textbf{Face-Simi} &
\textbf{Score} & \textbf{CLIP-I}
\\
\hline\hline

\multirow{3}{*}{\shortstack{\textbf{Upper}\\\textbf{Bound}}}
& \textcolor{gray}{GPT-4o+TP} & \textcolor{gray}{200B} & \textcolor{gray}{$\sim$100} & \textcolor{gray}{-}
& \textcolor{gray}{0.742} & \textcolor{gray}{0.473} & \textcolor{gray}{0.676} & \textcolor{gray}{0.610} & \textcolor{gray}{0.685}
& \textcolor{gray}{0.689} & \textcolor{gray}{0.301} & \textcolor{gray}{0.626} & \textcolor{gray}{0.198}
& \textcolor{gray}{0.780} & \textcolor{gray}{0.690}
\\
& \textcolor{gray}{GPT-4o+IP} & \textcolor{gray}{200B} & \textcolor{gray}{$\sim$1,000} & \textcolor{gray}{-}
& \textcolor{gray}{0.773} & \textcolor{gray}{0.543} & \textcolor{gray}{0.685} & \textcolor{gray}{0.589} & \textcolor{gray}{0.652}
& \textcolor{gray}{0.794} & \textcolor{gray}{0.310} & \textcolor{gray}{0.722} & \textcolor{gray}{0.559}
& \textcolor{gray}{0.782} & \textcolor{gray}{0.792}
\\
& Real Images & - & - & -
& - & - & - & - & -
& 0.832 & - & 0.728 & 0.739
& - & 0.832
\\
\hline

\multirow{5}{*}{\shortstack{\textbf{Und.}\\\textbf{Only}}}
& \textcolor{gray}{Yo'LLaVA} & \textcolor{gray}{13B} & \textcolor{gray}{16} & \textcolor{gray}{$\sim$100}
& \textcolor{gray}{0.919} & \textcolor{gray}{0.609} & \textcolor{gray}{0.629} & \textcolor{gray}{0.612} & \textcolor{gray}{0.593}
& \textcolor{gray}{-} & \textcolor{gray}{-} & \textcolor{gray}{-} & \textcolor{gray}{-}
& \textcolor{gray}{-} & \textcolor{gray}{-}
\\
& \textcolor{gray}{MC-LLaVA} & \textcolor{gray}{13B} & \textcolor{gray}{16} & \textcolor{gray}{$\sim$10}
& \textcolor{gray}{0.924} & \textcolor{gray}{0.628} & \textcolor{gray}{0.637} & \textcolor{gray}{0.601} & \textcolor{gray}{0.583}
& \textcolor{gray}{-} & \textcolor{gray}{-} & \textcolor{gray}{-} & \textcolor{gray}{-}
& \textcolor{gray}{-} & \textcolor{gray}{-}
\\
& \textcolor{gray}{RAP-MLLM} & \textcolor{gray}{13B} & \textcolor{gray}{$\sim$1,000} & \textcolor{gray}{-}
& \textcolor{gray}{0.940} & \textcolor{gray}{0.616} & \textcolor{gray}{0.616} & \textcolor{gray}{0.712} & \textcolor{gray}{0.722}
& \textcolor{gray}{-} & \textcolor{gray}{-} & \textcolor{gray}{-} & \textcolor{gray}{-}
& \textcolor{gray}{-} & \textcolor{gray}{-}
\\
& \textcolor{gray}{Qwen2.5-VL + TP} & \textcolor{gray}{3B} & \textcolor{gray}{$\sim$100} & \textcolor{gray}{-}
& \textcolor{gray}{0.660} & \textcolor{gray}{0.407} & \textcolor{gray}{0.727} & \textcolor{gray}{0.574} & \textcolor{gray}{0.774}
& \textcolor{gray}{-} & \textcolor{gray}{-} & \textcolor{gray}{-} & \textcolor{gray}{-}
& \textcolor{gray}{-} & \textcolor{gray}{-}
\\
\rowcolor{rowgray}
& Yo'LLaVA(Phi-1.5) & 1.3B & 16 & $\sim$100
& 0.765 & 0.488 & 0.497 & 0.510 & 0.494
& \textcolor{gray}{-} & \textcolor{gray}{-} & \textcolor{gray}{-} & \textcolor{gray}{-}
& \textcolor{gray}{-} & \textcolor{gray}{-}
\\
\hline

\multirow{2}{*}{\textbf{Gen. Only}}
& \textcolor{gray}{Textual Inversion} & \textcolor{gray}{1.0B} & \textcolor{gray}{-} & \textcolor{gray}{$\sim$10}
& \textcolor{gray}{-} & \textcolor{gray}{-} & \textcolor{gray}{-} & \textcolor{gray}{-} & \textcolor{gray}{-}
& \textcolor{gray}{0.630} & \textcolor{gray}{0.247} & \textcolor{gray}{0.569} & \textcolor{gray}{0.371}
& \textcolor{gray}{0.070} & \textcolor{gray}{0.628}
\\
& \textcolor{gray}{DreamBooth (SD)} & \textcolor{gray}{1.0B} & \textcolor{gray}{-} & \textcolor{gray}{$\sim$10}
& \textcolor{gray}{-} & \textcolor{gray}{-} & \textcolor{gray}{-} & \textcolor{gray}{-} & \textcolor{gray}{-}
& \textcolor{gray}{0.649} & \textcolor{gray}{0.281} & \textcolor{gray}{0.591} & \textcolor{gray}{0.436}
& \textcolor{gray}{0.071} & \textcolor{gray}{0.650}
\\
\hline

\multirow{5}{*}{\shortstack{\textbf{Unified}\\\textbf{Model}}}
& Chameleon+TP & 7B & $\sim$100 & -
& 0.690 & 0.413 & 0.488 & 0.509 & 0.564
& 0.547 & 0.176 & 0.509 & 0.011
& 0.329 & 0.549
\\
& Chameleon+IP & 7B & $\sim$1,000 & -
& 0.493 & 0.445 & 0.498 & 0.407 & 0.535
& 0.523 & 0.160 & 0.469 & 0.066
& 0.299 & 0.499
\\
& Show-o+TP & 1.3B & $\sim$100 & -
& 0.566 & 0.461 & 0.409 & 0.504 & 0.579
& 0.664 & 0.264 & 0.553 & 0.048
& \cellcolor{bestred}0.770 & 0.660
\\
& Yo'Chameleon & 7B & 32 & $\sim$1,000
& 0.764 & 0.474 & 0.507 & 0.510 & 0.581
& 0.697 & 0.236 & 0.590 & 0.224
& 0.266 & 0.698
\\
& UniCTokens & 1.3B & 32 & $\sim$10
& \cellcolor{secondblue}0.790 & \cellcolor{secondblue}0.503 & \cellcolor{secondblue}0.523 & \cellcolor{secondblue}0.544 & \cellcolor{secondblue}0.603
& \cellcolor{secondblue}0.750 & \cellcolor{secondblue}0.282 & \cellcolor{secondblue}0.646 & \cellcolor{secondblue}0.334
& 0.359 & \cellcolor{secondblue}0.749
\\
& ToTo (Ours) & 1.3B & $\sim$26 & $\sim$10
& \cellcolor{bestred}0.848 & \cellcolor{bestred}0.548 & \cellcolor{bestred}0.589 & \cellcolor{bestred}0.551 & \cellcolor{bestred}0.624
& \cellcolor{bestred}0.758 & \cellcolor{bestred}0.283 & \cellcolor{bestred}0.648 & \cellcolor{bestred}0.351
& \cellcolor{secondblue}0.500 & \cellcolor{bestred}0.789
\\
\hline
\end{tabular}
}
\label{tab:main_results}
\end{table*}

\begin{table}[t]
\centering
\caption{
Quantitative comparison on personalized understanding. The \protect\colorbox{bestred}{best} and \protect\colorbox{secondblue}{second best} are highlighted.
}
\setlength{\tabcolsep}{3.2pt}
\renewcommand{\arraystretch}{1.05}
\resizebox{\columnwidth}{!}{
\begin{tabular}{
    c|l||c|c|c||c|ccc
}
\hline

\multirow{3}{*}{\textbf{Type}}
& \multirow{3}{*}{\textbf{Method}}
& \multirow{3}{*}{
    \shortstack{\textbf{Model}\\\textbf{Size}}}
& \multirow{3}{*}{\textbf{Token}}
& \multirow{3}{*}{
    \shortstack{\textbf{Training}\\\textbf{Images}}}
& \multicolumn{1}{||c|}{\textbf{Yo'LLaVA}}
& \multicolumn{3}{c}{\textbf{MC-LLaVA}}
\\
\cline{6-9}

& & & & &
\textbf{Rec}
& \textbf{Rec}
& \textbf{VQA}
& \textbf{QA}
\\
\cline{6-9}

& & & & &
\textbf{Weight}
& \textbf{Weight}
& \textbf{BLEU}
& \textbf{Acc}
\\
\hline\hline

\multirow{5}{*}{
    \shortstack{\textbf{Und.}\\\textbf{Only}}}
& \textcolor{gray}{LLaVA+TP}
& \textcolor{gray}{13B}
& \textcolor{gray}{$\sim$50}
& \textcolor{gray}{-}
& \textcolor{gray}{0.819}
& \textcolor{gray}{0.594}
& \textcolor{gray}{0.428}
& \textcolor{gray}{0.597}
\\

& \textcolor{gray}{Yo'LLaVA}
& \textcolor{gray}{13B}
& \textcolor{gray}{16}
& \textcolor{gray}{$\sim$100}
& \textcolor{gray}{0.924}
& \textcolor{gray}{0.841}
& \textcolor{gray}{0.643}
& \textcolor{gray}{0.703}
\\

& \textcolor{gray}{MC-LLaVA}
& \textcolor{gray}{13B}
& \textcolor{gray}{16}
& \textcolor{gray}{$\sim$10}
& \textcolor{gray}{0.947}
& \textcolor{gray}{0.912}
& \textcolor{gray}{0.679}
& \textcolor{gray}{0.723}
\\

& \textcolor{gray}{Qwen2.5-VL+TP}
& \textcolor{gray}{3B}
& \textcolor{gray}{32}
& \textcolor{gray}{-}
& \textcolor{gray}{0.671}
& \textcolor{gray}{0.621}
& \textcolor{gray}{0.423}
& \textcolor{gray}{0.562}
\\

\rowcolor{rowgray}
& Yo'LLaVA(Phi-1.5)
& 1.3B & 16 & $\sim$100
& 0.792
& 0.714
& 0.512
& 0.603
\\
\hline

\multirow{5}{*}{
    \shortstack{\textbf{Unified}\\\textbf{Model}}}
& Chameleon+TP
& 7B & $\sim$64 & -
& 0.727
& 0.637
& 0.421
& 0.662
\\

& Yo'Chameleon
& 7B & 32 & $\sim$1,000
& 0.845
& 0.741
& 0.597
& 0.670
\\

& Show-o+TP
& 1.3B & $\sim$64 & -
& 0.691
& 0.601
& 0.587
& 0.469
\\

& UniCTokens
& 1.3B & 32 & $\sim$10
& \cellcolor{secondblue}0.852
& \cellcolor{secondblue}0.754
& \cellcolor{secondblue}0.630
& \cellcolor{secondblue}0.679
\\

& ToTo(Ours)
& 1.3B & $\sim$26 & $\sim$10
& \cellcolor{bestred}0.895
& \cellcolor{bestred}0.783
& \cellcolor{bestred}0.670
& \cellcolor{bestred}0.710
\\
\hline
\end{tabular}
}
\label{tab:understanding_results}
\end{table}

\begin{table}[t]
\centering
\caption{
Quantitative comparison on personalized generation. The \protect\colorbox{bestred}{best} and \protect\colorbox{secondblue}{second best} are highlighted.
}
\setlength{\tabcolsep}{3.0pt}
\renewcommand{\arraystretch}{1.05}
\resizebox{\columnwidth}{!}{
\begin{tabular}{
    c|l||c|c|c||   
    cc|c            
}
\hline
\multirow{2}{*}{\textbf{Type}}
& \multirow{2}{*}{\textbf{Method}}
& \multirow{2}{*}{\shortstack{\textbf{Model}\\\textbf{Size}}}
& \multirow{2}{*}{\textbf{Token}}
& \multirow{2}{*}{\shortstack{\textbf{Training}\\\textbf{Images}}}
& \multicolumn{2}{c|}{\textbf{DreamBench}}
& \textbf{Yo'LLaVA}
\\
\cline{6-8}

& & & & &
\textbf{CLIP-I} & \textbf{CLIP-T} &
\textbf{CLIP-I}
\\
\hline\hline

\multirow{4}{*}{\shortstack{\textbf{Gen.}\\\textbf{Only}}}
& \textcolor{gray}{Real Images} & \textcolor{gray}{-} & \textcolor{gray}{-} & \textcolor{gray}{-}
& \textcolor{gray}{0.885} & \textcolor{gray}{-} & \textcolor{gray}{0.851}
\\
& \textcolor{gray}{DreamBooth} & \textcolor{gray}{1.0B} & \textcolor{gray}{-} & \textcolor{gray}{$\sim$10}
& \textcolor{gray}{0.701} & \textcolor{gray}{0.283} & \textcolor{gray}{0.632}
\\
& \textcolor{gray}{DreamBooth} & \textcolor{gray}{1.0B} & \textcolor{gray}{-} & \textcolor{gray}{$\sim$3000}
& \textcolor{gray}{0.803} & \textcolor{gray}{0.305} & \textcolor{gray}{0.800}
\\
& \textcolor{gray}{Textual Inversion} & \textcolor{gray}{1.0B} & \textcolor{gray}{-} & \textcolor{gray}{$\sim$10}
& \textcolor{gray}{0.687} & \textcolor{gray}{0.271} & \textcolor{gray}{0.619}
\\
\hline

\multirow{5}{*}{\shortstack{\textbf{Unified}\\\textbf{Model}}}
& Chameleon+TP & 7B & $\sim$100 & -
& 0.599 & 0.180 & 0.566
\\
& Chameleon+IP & 7B & $\sim$1,000 & -
& 0.581 & 0.159 & 0.487
\\
& Show-o+TP & 1.3B & $\sim$100 & -
& 0.690 & 0.247 & 0.665
\\
& Yo'Chameleon & 7B & 32 & $\sim$1,000
& 0.795 & 0.225 & 0.783
\\
& UniCTokens & 1.3B & 32 & $\sim$10
& \cellcolor{secondblue}0.800 & \cellcolor{secondblue}0.287 & \cellcolor{secondblue}0.794
\\
& ToTo (Ours) & 1.3B & $\sim$26 & $\sim$10
& \cellcolor{bestred}0.812 & \cellcolor{bestred}0.298 & \cellcolor{bestred}0.814
\\
\hline
\end{tabular}
}
\label{tab:generation_results}
\end{table}

\begin{table*}[t]
\centering
\setlength{\tabcolsep}{4.0pt}
\renewcommand{\arraystretch}{1.10}
\caption{
Ablation study of ToTo on UnifyBench.
We compare fixed token-sharing strategies and the individual
contributions of NTGS, CGM, and STR.
}
\resizebox{\textwidth}{!}{
\begin{tabular}{
    l|c||
    c|cc|cc||
    ccc|c||
    cc
}
\hline
\multirow{3}{*}{\textbf{Methods}}
& \multirow{3}{*}{\textbf{Tokens}}
& \multicolumn{5}{c||}{
    \textbf{Personalized Understanding}}
& \multicolumn{4}{c||}{
    \textbf{Personalized Generation}}
& \multicolumn{2}{c}{\multirow{2}{*}{\textbf{PARG}}}
\\
\cline{3-7} \cline{8-11}

& &
\multicolumn{1}{c|}{\textbf{Rec.}}
& \multicolumn{2}{c|}{\textbf{VQA}}
& \multicolumn{2}{c||}{\textbf{QA}}
& \multicolumn{3}{c|}{\textbf{Pure Gen.}}
& \multicolumn{1}{c||}{\textbf{People Gen.}}
& \multicolumn{2}{c}{}
\\
\cline{3-3} \cline{4-5} \cline{6-7}
\cline{8-10} \cline{11-11} \cline{12-13}

& &
\textbf{Weight}
& \textbf{BLEU} & \textbf{GPT}
& \textbf{BLEU} & \textbf{GPT}
& \textbf{CLIP-I} & \textbf{CLIP-T} & \textbf{DINO}
& \textbf{Face-Simi}
& \textbf{Score} & \textbf{CLIP-I}
\\
\hline\hline

\multicolumn{13}{l}{
\textit{Fixed Token-Sharing Strategies}
}\\

Fully Shared
& 16
& 0.738 & 0.461 & 0.480 & 0.484 & 0.552
& 0.702 & 0.260 & 0.605 & 0.291
& 0.285 & 0.693
\\

Partially Shared
& 32
& 0.772 & 0.490 & 0.511 & 0.527 & 0.581
& 0.735 & 0.276 & 0.635 & 0.320
& 0.332 & 0.729
\\

Fully Independent
& 32
& 0.758 & 0.483 & 0.500 & 0.520 & 0.575
& 0.717 & 0.266 & 0.619 & 0.303
& 0.314 & 0.708
\\

\hline

\multicolumn{13}{l}{
\textit{Dynamic Topology Ablations}
}\\

NTGS Only
& 32
& 0.784 & 0.498 & 0.518 & 0.539 & 0.599
& 0.741 & 0.279 & 0.640 & 0.329
& 0.352 & 0.744
\\

CGM Only
& $\sim$28
& 0.778 & 0.495 & 0.516 & 0.536 & 0.595
& 0.744 & 0.280 & 0.643 & 0.331
& 0.350 & 0.747
\\

ToTo w/o STR
& $\sim$26
& 0.813 & 0.522 & 0.552 & 0.542 & 0.611
& 0.749 & 0.281 & 0.645 & 0.338
& 0.408 & 0.763
\\

\hline

\rowcolor{rowgray}
ToTo (Ours)
& $\sim$26
& 0.848
& 0.548
& 0.589
& 0.551
& 0.624
& 0.758
& 0.283
& 0.648
& 0.351
& 0.500
& 0.789
\\

\hline
\end{tabular}
}
\label{tab:ToTo_ablation}
\end{table*}

\noindent\textbf{STR after CGM.}
STR after CGM requires a different treatment.
A naive strategy would restore the two task-specific representations saved before
the CGM transition.
However, this would also discard the common knowledge accumulated while the pair
was trained in the shared state during the trial period.

To preserve such progress, before CGM we decompose the task-specific
representations into a common center and task-specific residuals:
\begin{equation}
\mathbf{c}_{i}^{\mathrm{pre}}
=\frac{\mathbf{z}_{i}^{U,\mathrm{pre}}+
\mathbf{z}_{i}^{G,\mathrm{pre}}}{2}.
\label{eq:rollback_center}
\end{equation}
\begin{equation}
\mathbf{r}_{i}^{k}
=\mathbf{z}_{i}^{k,\mathrm{pre}}-
\mathbf{c}_{i}^{\mathrm{pre}},\quad k\in\{U,G\}.
\label{eq:rollback_residual}
\end{equation}
During the trial, the fused representation continues to evolve and reaches a new
shared center $\mathbf{c}_{i}^{\mathrm{cur}}$.
If STR subsequently rejects the CGM transition, we recover task-specific
representations by transporting the stored residuals to this updated center:
\begin{equation}
\mathbf{z}_{i}^{k}
=
\mathbf{c}_{i}^{\mathrm{cur}}
+
\mathbf{r}_{i}^{k},
\qquad
k\in\{U,G\}.
\label{eq:Merging_rollback}
\end{equation}
In this way, STR restores the specialization that existed before CGM while
retaining the common progress learned during the trial, instead of simply returning
to stale pre-transition parameters.

\section{Experiments}
\label{sec:experiments}

\subsection{Experimental Setup}
\label{sec:exp_setup}

\noindent\textbf{Datasets.}
We primarily evaluate ToTo on UnifyBench~\cite{UniCTokens}, which contains 20 personalized concepts and covers understanding, generation, and personalized attribute-reasoning generation (PARG).
We further evaluate personalized understanding on Yo'LLaVA~\cite{YoLLaVA} and MC-LLaVA~\cite{MC-LLaVA}, and personalized generation on DreamBench~\cite{DreamBooth} and Yo'LLaVA.

\noindent\textbf{Implementation Details.}
We implement ToTo on Show-o~\cite{showo} (1.3B parameters) at $512\times512$ resolution.
Following UniCTokens~\cite{UniCTokens}, we freeze the backbone and optimize personalized tokens and task-specific U-G experts.
Each concept uses 16 token atoms, trained for 20 epochs with AdamW~\cite{AdamW}.
The learning rates are $1\times10^{-3}$ for tokens and $1\times10^{-4}$ for U-G experts, with topology probing every 100 steps. Further implementation details are provided in the appendix.

\noindent\textbf{Baselines.}
We compare with understanding-oriented methods (Yo'LLaVA~\cite{YoLLaVA}, MC-LLaVA~\cite{MC-LLaVA}, RAP-MLLM~\cite{RAP-MLLM}), generation-oriented methods (Textual Inversion~\cite{TextualInversion}, DreamBooth~\cite{DreamBooth}), and unified personalization methods (Yo'Chameleon~\cite{YoChameleon}, UniCTokens~\cite{UniCTokens}).
We also include prompting-based baselines (Show-o~\cite{showo}, Chameleon~\cite{Chameloen}, GPT-4o~\cite{GPT-4o}, Qwen2.5-VL~\cite{QwenVL2.5}) and real-image references.

\noindent\textbf{Evaluation Metrics.}
For understanding, we report class-balanced recognition accuracy (Rec. Weight), VQA, and textual QA, using BLEU and GPT-based scores on UnifyBench and benchmark-specific metrics elsewhere.
For generation, we use CLIP-I, CLIP-T~\cite{Clip}, DINO similarity~\cite{DINO}, and facial similarity for human concepts.
PARG is evaluated using attribute consistency and CLIP-I.
All results are averaged across concepts following the respective benchmark protocols.

\begin{figure*}[!t]
\centering
\includegraphics[width=1\textwidth]{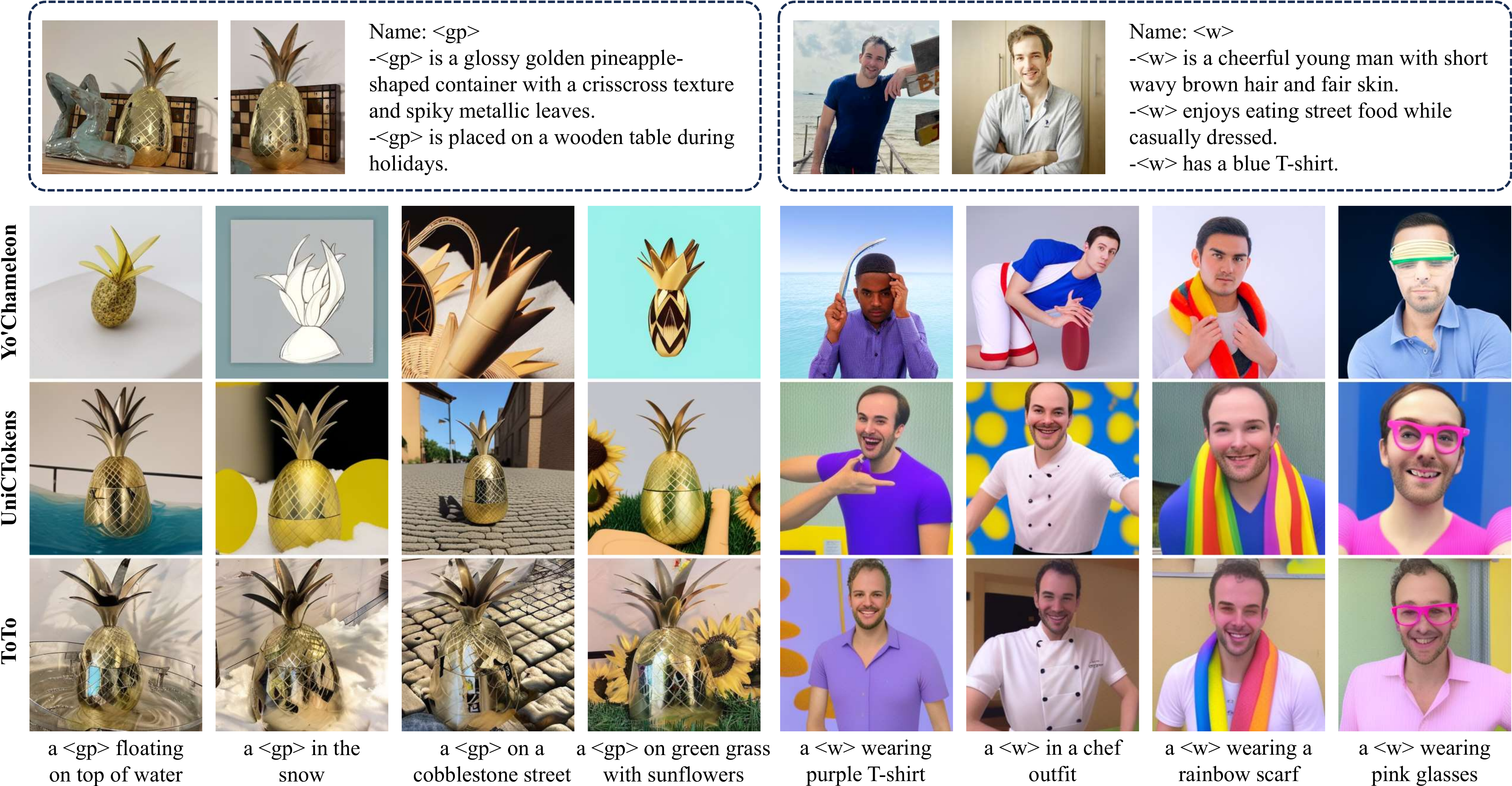}
\caption{
Qualitative comparison of Yo'Chameleon, UniCTokens, and ToTo.
}
\label{show}
\end{figure*}

\subsection{Main Results}
\label{sec:main_results}

\noindent\textbf{Unified Personalized Understanding.}
Table~\ref{tab:main_results} compares ToTo with understanding-only, generation-only, and unified personalization methods.
On UnifyBench, ToTo outperforms UniCTokens across all understanding metrics, improving recognition from 0.790 to 0.848 and VQA GPT from 0.523 to 0.589.
These gains generalize to Yo'LLaVA and MC-LLaVA (Table~\ref{tab:understanding_results}), with recognition improving from 0.852 to 0.895 on Yo'LLaVA and consistent improvements across recognition, VQA, and QA on MC-LLaVA.
Unlike understanding-only methods, ToTo also supports personalized image generation within the same model.

\noindent\textbf{Personalized Image Generation.}
ToTo improves all generation metrics over UniCTokens on UnifyBench (Table~\ref{tab:main_results}), including CLIP-I, CLIP-T, DINO similarity, and facial similarity.
Similar gains on DreamBench and Yo'LLaVA (Table~\ref{tab:generation_results}) demonstrate consistent improvements across benchmarks.
Fig.~\ref{show} further illustrates ToTo's ability to preserve concept identity across diverse generation prompts.
These results, achieved alongside stronger understanding performance, highlight the benefits of adaptive U-G sharing.
Moreover, ToTo uses approximately 26 personalized token embeddings, compared with 32 for UniCTokens.

\noindent\textbf{Personalized Attribute-Reasoning Generation.}
PARG evaluates personalized generation under attribute-specific instructions.
ToTo improves the PARG score from 0.359 to 0.500 and CLIP-I from 0.749 to 0.789 over UniCTokens, indicating better attribute adherence and identity preservation.
Although text-prompted Show-o achieves a higher attribute score, its lower CLIP-I highlights the trade-off between attribute adherence and concept consistency.

\begin{figure*}[!t]
\centering
\includegraphics[width=1\textwidth]{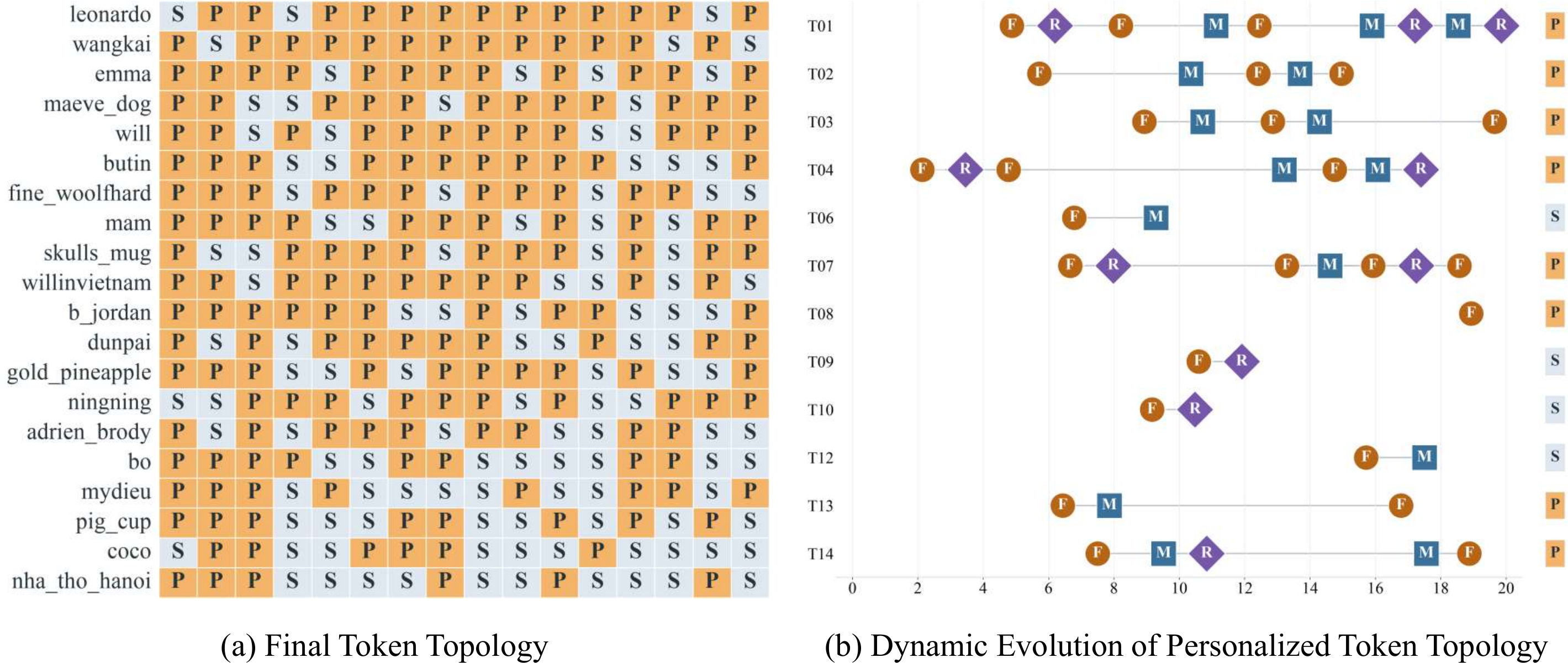}
\caption{Token-topology adaptation across concepts. (a) Final shared (S) and split (P) atom states across 20 concepts, where P indicates a pair of task-specific token embeddings. (b) Representative topology transitions: NTGS (F), CGM (M), and STR (R).
}
\label{ab}
\end{figure*}

\subsection{Ablation Studies}
\label{sec:ablation}

\noindent\textbf{Component-wise Ablation.}
We first evaluate the contributions of NTGS, CGM, and STR.
For CGM Only, all token atoms are initialized in the split state to enable merging, whereas NTGS Only follows the default shared initialization.
Table~\ref{tab:ToTo_ablation} shows that NTGS Only and CGM Only achieve recognition scores of 0.784 and 0.778, respectively, below the full model's 0.848.
Removing STR reduces recognition from 0.848 to 0.813 and the PARG score from 0.500 to 0.408.
The full model also achieves the highest generation CLIP-I (0.758), demonstrating the benefits of bidirectional topology evolution and selective rollback.

\noindent\textbf{Fixed vs. Adaptive Token Sharing.}
We compare ToTo with fully shared, partially shared, and fully independent token configurations under the same evaluation setting.
Among these fixed variants in Table~\ref{tab:ToTo_ablation}, partial sharing achieves the best recognition (0.772) and generation CLIP-I (0.735).
ToTo improves these scores to 0.848 and 0.758, respectively, while increasing the PARG score from 0.332 to 0.500.
These results demonstrate the advantage of adapting token-sharing relationships over predefined configurations.

\noindent\textbf{Probing Interval.}
We evaluate different probing intervals to examine how the frequency of topology adjustments influences personalization performance.
Table~\ref{tab:probe_interval} shows that probing every 100 steps achieves the best results across all five metrics, including recognition (0.848) and CLIP-I (0.758), outperforming both shorter and longer intervals.
We therefore adopt 100 steps as the default setting.

\noindent\textbf{Rollback Strategy Comparison.}
Table~\ref{tab:rollback_ablation} compares ToTo without rollback, with selective rollback (STR), and with full rollback.
STR improves Rec. Weight from 0.813 to 0.848, VQA BLEU from 0.522 to 0.548, and CLIP-I from 0.749 to 0.758, with only a 1.6\% increase in training time.
Compared with full rollback, STR achieves competitive performance while reducing training time by 17.3\%, demonstrating its effectiveness and efficiency.

\begin{table}[t]
\centering
\caption{
Sensitivity to the probe interval.
Results are reported for probe intervals of 50, 75, 100, and 125 steps.
}
\setlength{\tabcolsep}{3.2pt}
\renewcommand{\arraystretch}{1.05}
\resizebox{\columnwidth}{!}{
\begin{tabular}{c|c|c|c||cc}
\hline

\multirow{3}{*}{
    \shortstack{\textbf{Probe}\\\textbf{Interval}}
}
& \multicolumn{3}{|c||}{
    \textbf{Personalized Understanding}
}
& \multicolumn{2}{c}{
    \textbf{Personalized Generation}
}
\\
\cline{2-6}

&
\textbf{Rec.}
& \textbf{VQA}
& \textbf{QA}
& \multicolumn{2}{c}{
    \textbf{Pure Gen.}
}
\\
\cline{2-6}

&
\textbf{Weight}
& \textbf{BLEU}
& \textbf{BLEU}
& \textbf{CLIP-I}
& \textbf{CLIP-T}
\\
\hline\hline

50
& 0.831
& 0.534
& 0.538
& 0.749
& 0.278
\\

75
& 0.843
& 0.542
& 0.547
& 0.755
& 0.281
\\

\rowcolor{rowgray}
100
& 0.848
& 0.548
& 0.551
& 0.758
& 0.283
\\

125
& 0.839
& 0.543
& 0.545
& 0.753
& 0.280
\\

\hline
\end{tabular}
}
\label{tab:probe_interval}
\end{table}

\begin{table}[t]
\centering
\caption{
Comparison of rollback strategies in terms of
personalized understanding, generation, and
computational efficiency.
}
\setlength{\tabcolsep}{6pt}
\renewcommand{\arraystretch}{1.12}
\resizebox{\columnwidth}{!}{
\begin{tabular}{l|cccc}
\hline
\textbf{Strategy}
& \textbf{Rec. Weight}
& \textbf{VQA BLEU}
& \textbf{CLIP-I}
& \textbf{Time (s)} \\
\hline\hline

w/o STR
& 0.813 & 0.522 & 0.749 & 347.31 \\

\rowcolor{rowgray}w/ STR
& 0.848 & 0.548 & 0.758 & 352.73\\

w/ Full Rollback
& 0.851 & 0.544 & 0.761 & 426.43\\

\hline
\end{tabular}
}
\label{tab:rollback_ablation}
\end{table}

\subsection{Token Topology Evolution}
\label{sec:topology_evolution}

We analyze the token topologies learned by ToTo and their evolution during training.
Fig.~\ref{ab}(a) shows the final topologies of 20 UnifyBench concepts, with different combinations of shared and task-specific tokens.
Fig.~\ref{ab}(b) illustrates NTGS, CGM, and STR events, including topology changes that are later rolled back.
These results show that ToTo adapts token topology during training rather than using a fixed configuration.

\section{Conclusion}
\label{sec:conclusion}

In this paper, we investigate the evolving conflicts between personalized understanding and generation in unified multimodal models.
We reveal that U-G sharing compatibility varies across token pairs and training stages, challenging fixed token-sharing strategies.
To address this challenge, we propose ToTo, which dynamically adapts token-sharing topology through Negative-Transfer-Guided Splitting, Compatibility-Guided Merging, and Selective Topology Rollback.
By balancing beneficial knowledge transfer and cross-task interference, ToTo achieves consistent improvements in personalized understanding, image generation, and attribute-reasoning generation with compact representations.
Nevertheless, periodic compatibility probing and topology verification introduce additional training overhead.
Future work will explore more efficient topology adaptation for scalable unified multimodal personalization.

\section*{LLM Usage Statement}
ChatGPT was used to assist with code development
and checking grammatical and typographical errors in
the manuscript. All AI-assisted outputs were reviewed
and verified by the authors.
{
    \small
    \bibliographystyle{ieeenat_fullname}
    \bibliography{main}
}


\end{document}